\documentclass[letterpaper]{article}
\usepackage{aaai2027}

\newcommand{\one}[1]{#1}
\usepackage[hyphens]{url}
\usepackage{graphicx}
\usepackage{amsmath}
\usepackage{amsthm}
\usepackage{booktabs}
\usepackage{caption}
\usepackage{array}
\usepackage{natbib}

\usepackage{amssymb}
\usepackage{bm}
\usepackage{multirow}
\usepackage{makecell}
\usepackage{tabularx}
\newcolumntype{Y}{>{\centering\arraybackslash}X}
\usepackage[table]{xcolor}
\newtheorem{proposition}{Proposition}
\newtheorem{corollary}{Corollary}

\title{Constraint-Guided Training Control: Hierarchical Constraints and Feedback Cooling for Stabilizing Multi-Objective Co-Learning}

\author{Yao Zeng\textsuperscript{\rm 1,\rm 2}\equalcontrib,
    Zhuo Li\textsuperscript{\rm 1,\rm 2}\equalcontrib,
    Mengfei Wang\textsuperscript{\rm 1,\rm 2},
    Qiang Sun\textsuperscript{\rm 3},\\
    Shangbo Du\textsuperscript{\rm 3},
    Ruipeng Zhang\textsuperscript{\rm 1,\rm 2}\thanks{Corresponding authors.},
    Yuehua Li\textsuperscript{\rm 1,\rm 2}\footnotemark[\value{footnote}]
}
\affiliations{\textsuperscript{\rm 1}School of Information and Intelligent Science, Donghua University, Shanghai\\
    \textsuperscript{\rm 2}Institute of Diagnostic and Interventional Radiology,\\
    Shanghai Sixth People's Hospital Affiliated to Shanghai Jiao Tong University School of Medicine, Shanghai\\
    \textsuperscript{\rm 3}School of Chemical Equipment, Shenyang University of Technology, Shenyang\\
    zhangrp@sjtu.edu.cn, liyuehua77@sjtu.edu.cn
}

\begin{document}
\maketitle

\begin{abstract}
Integrating physical laws into deep learning offers a powerful paradigm for scientifically consistent modeling; however, in supervised settings, enforcing these constraints via physical residuals often introduces stiff gradients that destabilize optimization and drive predictions toward trivial low-magnitude solutions on complex geometries.
Existing multi-objective strategies generally perform \emph{passive balancing}---mitigating local gradient conflicts without constraining the cumulative, long-horizon influence of auxiliary objectives.
To address this limitation, we propose \emph{Constraint-Guided Training Control} (CGTC), a lightweight training-time controller for robust physics-regularized learning.
CGTC combines a supervision-centered safe-cone guard with log-domain feedback and event-triggered corrective actions to regulate both step-level auxiliary influence and long-horizon residual pressure.
Extensive experiments on the public Aneumo benchmark against eleven representative PINN optimization and multi-objective learning baselines demonstrate that CGTC effectively prevents flow-field collapse while substantially improving tail-sensitive physical consistency.
Across different point-cloud architectures and evaluation settings, CGTC further preserves predictive fidelity and maintains a stable, cost-effective physics--accuracy trade-off.
We release our code at \url{https://github.com/AI4Rad-SSPH/CGTC}.
\end{abstract}

\section{Introduction}

Physics-informed neural networks (PINNs) have emerged as an important paradigm for learning continuous fields under partial differential equation constraints~\cite{raissi2019physics}.
By directly embedding physical residuals into the training objective, PINNs can exploit governing equations to compensate for scarce or indirect supervision, encode physical invariants that are difficult to annotate explicitly, and improve extrapolation to out-of-distribution regimes~\cite{arzani2021uncovering,yu2025review}.
These properties have made PINNs an increasingly important tool for data--physics integration in scientific machine learning and application-oriented modeling~\cite{kissas2020machine}.

\begin{figure}[!t]
    \centering
    \includegraphics[width=0.9\columnwidth]{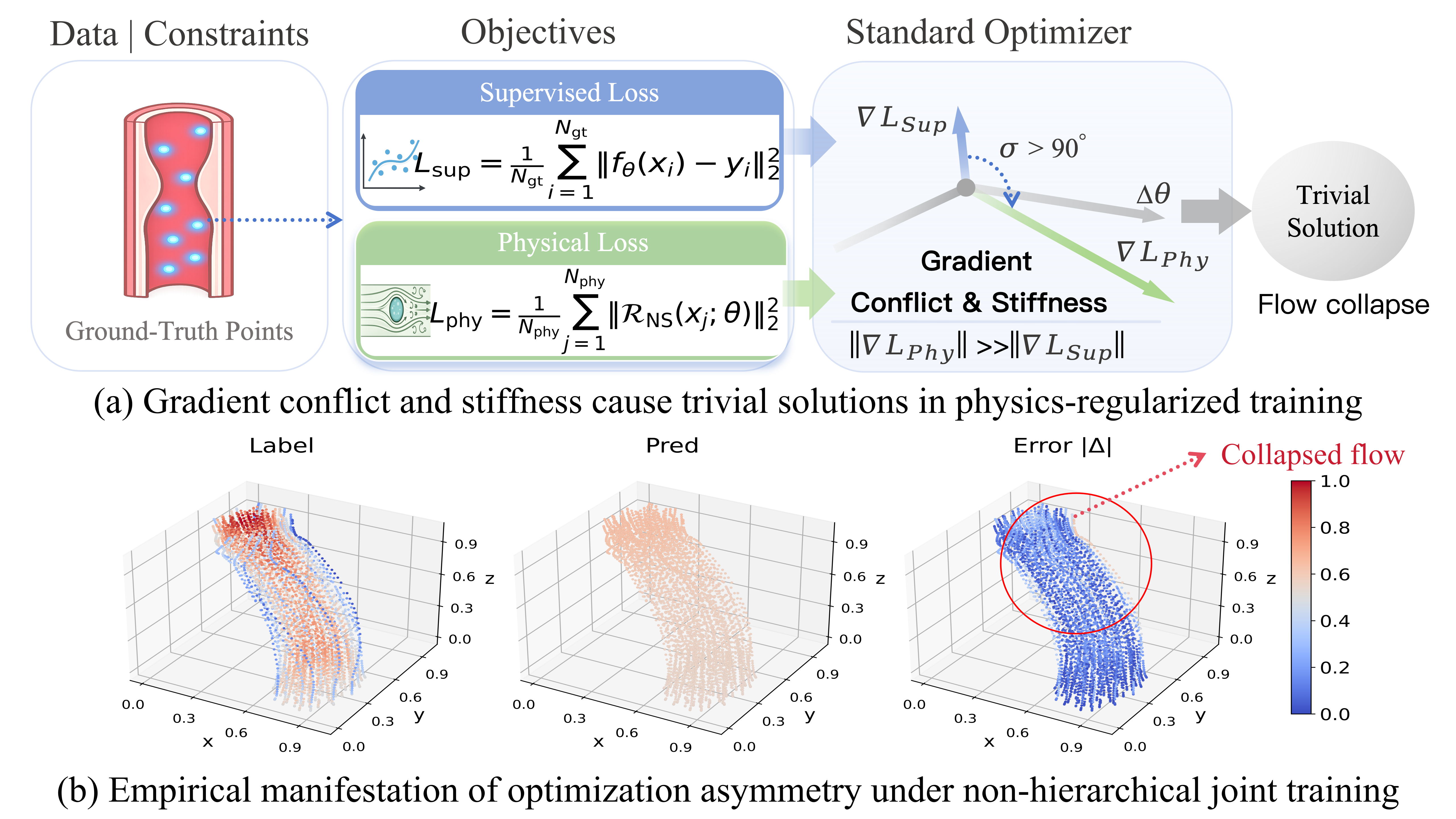}
    \caption{\textbf{Optimization imbalance in non-hierarchical physics-regularized training.} Local objective conflict and accumulated residual pressure can redirect optimization toward trivial low-magnitude solutions and flow-field collapse.}
    \label{fig:intro_1}
\end{figure}

However, introducing physical residuals into supervised learning gives rise to a challenging multi-objective optimization problem~\cite{sener2018multi}.
The supervised and physical objectives often differ substantially in dimensionality, numerical scale, loss curvature, and task priority, making PINNs susceptible to stiff residual gradients and biased optimization trajectories even under standard training settings~\cite{wang2021understanding,krishnapriyan2021characterizing,wang2022when}.
As illustrated in Fig.~\ref{fig:intro_1}(a), complex geometries, sparse point sampling, noise, and unit disparities can further amplify this mismatch~\cite{hao2024pinnacle}.
A large body of existing work addresses these optimization asymmetries through local loss reweighting~\cite{kendall2018multi,chen2018gradnorm,heydari2022softadapt,xiang2022self,liu2023famo} or gradient-level conflict mitigation~\cite{yu2020gradient,liu2021conflict,hwang2024dual,liu2025config,wang2025gradient}, a family of approaches that we collectively refer to as \emph{passive balancing}.
Although such methods can regulate loss scales or update directions using current or short-window statistics, they generally do not impose an explicit primary-task priority or constrain the cumulative influence of a stiff auxiliary objective over the full training trajectory.

In this paper, we investigate how this limitation manifests in practical hemodynamic flow-field prediction, where a supervised model infers continuous pressure and velocity fields from patient-specific vascular geometries~\cite{zhang2023physics,suk2026physics,li2026flowpredictor}.
The experiments in Fig.~\ref{fig:intro_1}(b) reveal a pronounced component-wise optimization asymmetry: pressure predictions typically converge rapidly, whereas velocity predictions progressively undergo magnitude attenuation and structural degradation, eventually resulting in flow-field collapse.
More importantly, a collapsed velocity field may still attain an apparently lower physical residual by suppressing its overall magnitude.
Thus, minimizing a scalarized objective does not necessarily recover the desired solution that jointly preserves predictive fidelity and physical consistency, and may instead favor a trivial low-residual state.
This behavior recurs across point-cloud backbones and anatomical settings, and is further reproduced in controlled experiments on PDEBench reported in the supplementary material~\cite{takamoto2022pdebench}.
These observations suggest that the failure is not merely caused by an unfavorable scalar weight, but reflects a trajectory-level pathology arising from insufficient regulation of accumulated auxiliary influence.
Passive-balancing methods may alleviate local gradient conflicts, yet still allow the physical objective to progressively dominate the optimization trajectory.

To address this limitation, we propose \emph{Constraint-Guided Training Control} (CGTC), a priority-aware hierarchical control framework that elevates physics-regularized co-training from passive objective balancing to explicit training-process regulation.
CGTC first obtains a supervised reference anchor, which establishes the primary optimization state before physical regularization is introduced.
At the step level, a supervision-centered safe-cone guard and a relative gradient-magnitude budget regulate the direction and strength of physical-gradient injection.
At the trajectory level, log-domain residual feedback is coupled with event-triggered attenuation, freezing, and backoff actions to correct unsafe training dynamics.
Together, these mechanisms constrain both instantaneous interference and accumulated residual pressure, thereby preventing flow-field collapse while maintaining a stable trade-off between predictive accuracy and physical consistency. our main contributions are as follows:
\begin{itemize}
    \item We identify collapse as a long-horizon optimization pathology in physics-regularized supervised learning and show that minimizing a scalarized objective may favor trivial low-residual solutions rather than the desired physics--accuracy trade-off.

    \item We introduce a plug-and-play controller that regulates both step-level gradient interference and long-term auxiliary influence.

    \item We conduct extensive experiments on the public Aneumo vascular-flow benchmark across diverse baselines, backbones, and anatomical settings, demonstrating that CGTC effectively prevents velocity collapse and maintains a stable physics--accuracy trade-off.
    
\end{itemize}

\begin{figure*}[t]
    \centering
    \includegraphics[width=0.90\linewidth]{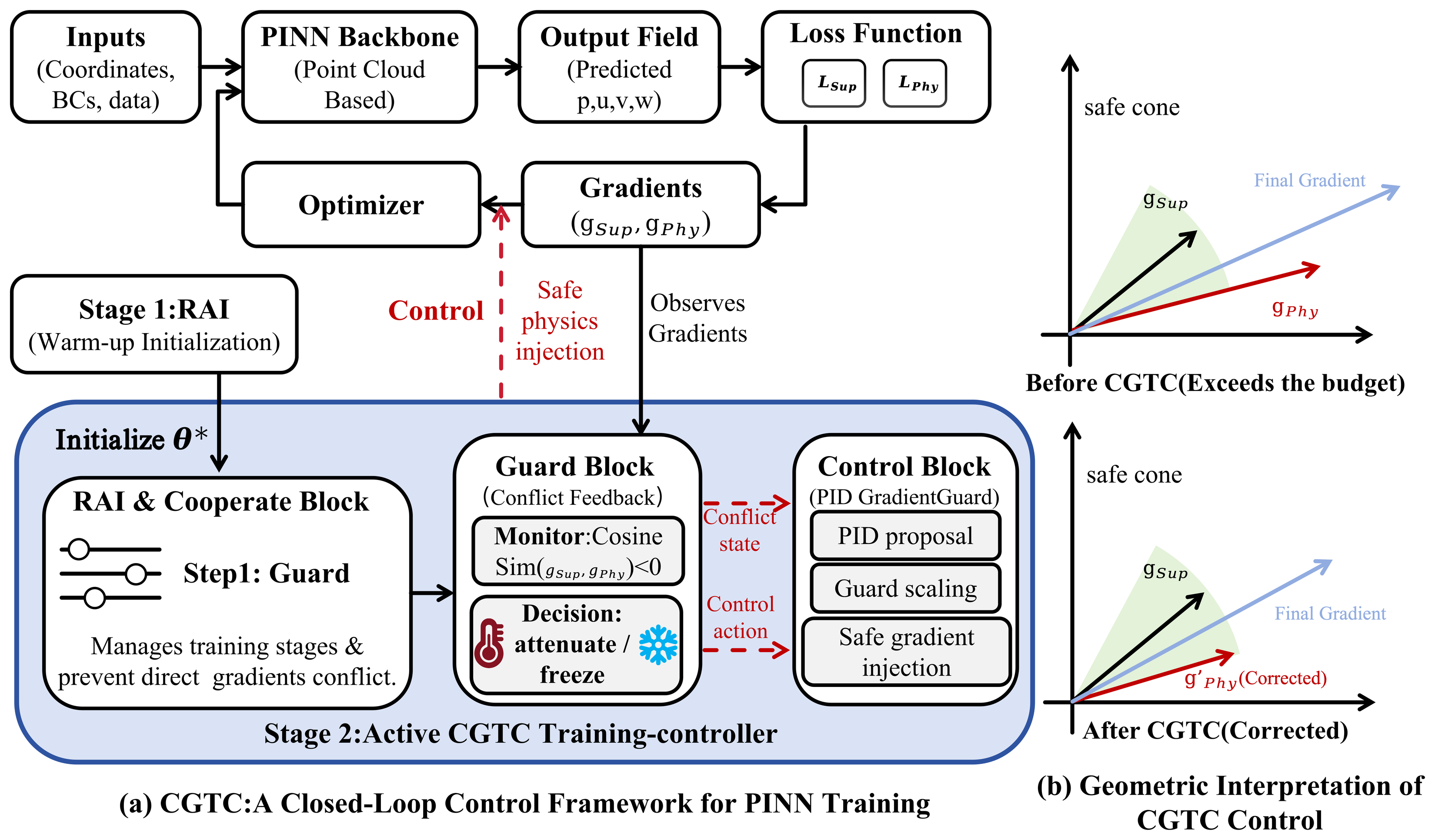}
    \caption{\textbf{Overview of CGTC.}
    (a) CGTC uses reference-anchor initialization (RAI) to obtain a supervised starting point, then performs active Stage-2 co-training through a guard block and a control block.
    (b) The guard injects the physics gradient only after correcting unsafe directions into a supervision-protective safe cone.}
    \label{fig:method_overview}
\end{figure*}

\section{Related Work}

Existing approaches to improving PINN trainability can be broadly grouped into objective reweighting, gradient modification, and architectural or constraint-enforcement strategies.

\paragraph{Loss reweighting and magnitude matching.}
Scalar reweighting methods compensate for objective-scale mismatch using predictive uncertainty~\cite{kendall2018multi}, relative training rates~\cite{chen2018gradnorm}, multitask progress~\cite{liu2023famo}, gradient statistics~\cite{vemuri2023gradient}, dynamic weights~\cite{xiang2022self,li2022dynamic}, or soft attention~\cite{heydari2022softadapt}.
Multi-objective evolutionary strategies further explore Pareto trade-offs between data fidelity and physical consistency~\cite{lu2023nsga}.
Although these methods alleviate magnitude imbalance, scalar adaptation alone may be insufficient when stiff residuals repeatedly dominate the effective update.
Moreover, most weighting rules do not explicitly encode an asymmetric priority between supervised prediction and auxiliary physics regularization.

\paragraph{Gradient conflict mitigation.}
Gradient-based methods modify update directions to reduce inter-objective interference.
PCGrad~\cite{yu2020gradient} and CAGrad~\cite{liu2021conflict} project or reweight task gradients, while random weighting~\cite{lin2022reasonable} and gradient sign dropout~\cite{chen2020just} introduce additional optimization diversity.
Recent PINN-specific approaches impose geometric or feasibility constraints through DCGD~\cite{hwang2024dual}, gradient alignment~\cite{wang2025gradient}, and conflict-free updates~\cite{liu2025config}.
RoPINN~\cite{wu2024ropinn} and causality-aware training~\cite{wang2022respecting} further improve trainability through region selection or temporal ordering.
These methods primarily regulate local updates, whereas CGTC additionally constrains the accumulated influence of the auxiliary objective over the training trajectory.

\paragraph{Architectural and enforcement improvements.}
Complementary studies improve PINN optimization by modifying the hypothesis space or the enforcement of physical constraints.
Representative strategies include domain decomposition~\cite{jagtap2020extended,cho2023separable}, operator learning~\cite{lu2021learning,li2021fourier,bischof2025hypino}, enriched representations~\cite{si2026complex,tancik2020fourier}, adaptive activations~\cite{jagtap2020adaptive}, transfer learning~\cite{desai2022one}, and hard constraints~\cite{lu2021physics}.
In point-cloud hemodynamics, PointNet++~\cite{qi2017pointnetplusplus}, DGCNN~\cite{wang2019dynamic}, specialized physics-informed architectures~\cite{mao2020physics,suk2026physics}, and dedicated benchmarks~\cite{hao2024pinnacle} provide the relevant modeling foundation.
Unlike architectural or enforcement-based approaches, CGTC operates at training time and treats physics as a budgeted auxiliary input, regulating both instantaneous gradient interference and long-term auxiliary influence.

\section{Methods}
\label{sec:methods}

\providecommand{\res}[2]{\makecell[c]{#1\\{\scriptsize$\pm$#2}}}
\providecommand{\resbest}[2]{\makecell[c]{\textbf{#1}\\{\scriptsize$\mathbf{\pm #2}$}}}
\newsavebox{\secondbestbox}
\providecommand{\secondmark}[1]{\sbox{\secondbestbox}{#1}\makebox[\wd\secondbestbox][c]{\rlap{\smash{\raisebox{-0.42ex}{\hspace*{0.11\wd\secondbestbox}\rule{0.78\wd\secondbestbox}{0.24pt}}}}\usebox{\secondbestbox}}}
\providecommand{\ressecond}[2]{\makecell[c]{#1\\{\scriptsize\secondmark{$\pm$#2}}}}
\providecommand{\resinline}[2]{\ensuremath{#1{\pm}#2}}
\providecommand{\resbold}[2]{\ensuremath{\mathbf{#1{\pm}#2}}}
\providecommand{\compactstd}[1]{{\scriptstyle\pm #1}}
\providecommand{\compactbest}[1]{\ensuremath{\mathbf{#1}}}
\providecommand{\compactsecond}[1]{\secondmark{\ensuremath{#1}}}
\providecommand{\best}[1]{\textbf{#1}}
\providecommand{\second}[1]{\secondmark{#1}}
\providecommand{\dirdown}{\hspace{0.2pt}\makebox[0pt][l]{\raisebox{0.18ex}{$\scriptscriptstyle\downarrow$}}}
\providecommand{\dirup}{\hspace{0.2pt}\makebox[0pt][l]{\raisebox{0.18ex}{$\scriptscriptstyle\uparrow$}}}
\providecommand{\supervisedrule}{\specialrule{0.4pt}{0pt}{0pt}}
\providecommand{\sens}[2]{\makecell[c]{#1\\/#2}}
\providecommand{\one}[1]{#1}
\newcolumntype{L}[1]{>{\centering\arraybackslash}m{#1}}
\newcolumntype{C}[1]{>{\centering\arraybackslash}m{#1}}

We propose \emph{Constraint-Guided Training Control} (CGTC), a priority-aware framework that treats supervision as the optimization reference and physics as a budgeted auxiliary input. Under a supervision-first policy, CGTC combines a step-level safe-cone guard with trajectory-level log-domain feedback and event-triggered corrective actions to prevent the physics objective from progressively dominating training.

\subsection{Optimization as Control}
\label{subsec:formulation}

Let $L_s$ and $L_p$ denote the supervised and physics objectives, respectively.
Conventional scalarization combines them through a weighted linear surrogate~\cite{sener2018multi}, but does not explicitly constrain the geometry of each update or the accumulated influence of the physics objective.
Such imbalance can produce unequal convergence rates across loss components and lead to training failure~\cite{wang2022when}; in our setting, its accumulated effect manifests as velocity attenuation and eventual flow-field collapse. CGTC reorganizes training into two stages.
Stage~1 obtains a supervised reference anchor
$\theta^\star\approx\operatorname*{arg\,min}_{\theta}L_s(\theta)$.
Stage~2 starts from $\theta^\star$ and introduces physics as a controlled auxiliary input:
\begin{equation}
\begin{aligned}
\lambda_t^{\mathrm{eff}}
&=e^{z_t}r_t,
&
\mathbf g_s^{(t)}
&=\nabla_\theta L_s(\theta_t),
\\
\mathbf g_p^{(t)}
&=\nabla_\theta
\bigl(\lambda_t^{\mathrm{eff}}L_p(\theta_t)\bigr),
&
\theta_{t+1}
&=\theta_t-\eta_t
\bigl(\mathbf g_s^{(t)}+\mathbf u_t\bigr).
\end{aligned}
\label{eq:cgtc_dynamics}
\end{equation}
Here, $e^{z_t}$ is the base physics weight, $r_t=r_{\mathrm{ramp}}(t)$ ramps up its effective value, and $\mathbf u_t$ is the physics input admitted by the guard.
Separating the proposed physics gradient $\mathbf g_p^{(t)}$ from the admitted input $\mathbf u_t$ enables explicit regulation of its direction and magnitude before updating the network.

\subsection{Supervision-Centered Safe-Cone Guard}
\label{subsec:safe_guard}

CGTC restricts the admitted physics input to the supervision-centered feasible set
\begin{equation}
\begin{aligned}
\mathcal C_{\delta,\rho}(\mathbf g_s)
=
\bigl\{\mathbf u:\;&
\langle\mathbf g_s,\mathbf u\rangle
\ge
-\delta\|\mathbf g_s\|_2^2,
\\
&
\|\mathbf u\|_2
\le
\rho_{\max}\|\mathbf g_s\|_2
\bigr\},
\end{aligned}
\label{eq:safe_cone}
\end{equation}
where $\delta\in[0,1)$ controls directional tolerance and
$\rho_{\max}>0$ specifies a supervision-relative magnitude budget.
The directional constraint limits how much supervised descent may be consumed by physics, whereas the norm constraint prevents the physics input from overwhelming the supervised gradient. For $\|\mathbf g_s^{(t)}\|_2>0$, CGTC first corrects an unsafe physics direction and then contracts its relative magnitude:
\begin{equation}
\begin{aligned}
\widetilde{\mathbf u}_t
&=
\mathbf g_p^{(t)}
+
\frac{
\bigl[
-\delta\|\mathbf g_s^{(t)}\|_2^2
-
\langle
\mathbf g_s^{(t)},\mathbf g_p^{(t)}
\rangle
\bigr]_+
}{
\|\mathbf g_s^{(t)}\|_2^2
}
\mathbf g_s^{(t)},
\\
\mathbf u_t
&=
\chi_t\widetilde{\mathbf u}_t,
\\
\chi_t
&=
1\wedge
\frac{
\rho_{\max}\|\mathbf g_s^{(t)}\|_2
}{
\|\widetilde{\mathbf u}_t\|_2+\varepsilon
}.
\end{aligned}
\label{eq:guard_operation}
\end{equation}
Here, $[x]_+=\max(x,0)$.
When $\delta=0$, the directional correction reduces to the one-sided conflict projection used by PCGrad~\cite{yu2020gradient}.
CGTC extends this local operation by interpreting $\delta$ as a supervised-descent budget and coupling directional correction with relative-magnitude control and temporal feedback.

Because $\chi_t\in[0,1]$, the contraction preserves the directional constraint and ensures
$\mathbf u_t\in\mathcal C_{\delta,\rho}(\mathbf g_s^{(t)})$.
The resulting update satisfies
\begin{equation}
\left\langle
\mathbf g_s^{(t)},
\mathbf g_s^{(t)}+\mathbf u_t
\right\rangle
\ge
(1-\delta)
\|\mathbf g_s^{(t)}\|_2^2
>
0.
\label{eq:descent_guarantee}
\end{equation}
Thus, the admitted physics input cannot reverse the first-order descent direction of the supervised objective.

\paragraph{Finite-step and trajectory-level guarantees.}
The first-order certificate in Eq.~\eqref{eq:descent_guarantee} extends to an actual finite-step decrease under a standard smoothness assumption.

\begin{proposition}[Finite-step supervised descent]
\label{prop:finite_step_descent}
Assume that $L_s$ is $\beta$-smooth and that
$\mathbf u_t\in
\mathcal C_{\delta,\rho}(\mathbf g_s^{(t)})$.
Then the update in Eq.~\eqref{eq:cgtc_dynamics} satisfies
\begin{equation}
\begin{aligned}
L_s(\theta_{t+1})
\le\;&
L_s(\theta_t)
-
\eta_t
\Bigl[
(1-\delta)
\\[-2pt]
&\qquad
-
\frac{\beta\eta_t}{2}
(1+\rho_{\max})^2
\Bigr]
\|\mathbf g_s^{(t)}\|_2^2.
\end{aligned}
\label{eq:finite_step_descent}
\end{equation}
Consequently, $L_s$ strictly decreases whenever
$\mathbf g_s^{(t)}\neq\mathbf 0$ and
$0<\eta_t<
2(1-\delta)/[\beta(1+\rho_{\max})^2]$.
\end{proposition}

The relative-magnitude constraint also induces a direct budget over the complete Stage-2 trajectory.

\begin{corollary}[Trajectory-level auxiliary budget]
\label{cor:trajectory_budget}
For any horizon $T$ and nonnegative step sizes
$\{\eta_t\}_{t=0}^{T-1}$,
\begin{equation}
\sum_{t=0}^{T-1}
\eta_t\|\mathbf u_t\|_2
\le
\rho_{\max}
\sum_{t=0}^{T-1}
\eta_t\|\mathbf g_s^{(t)}\|_2.
\label{eq:cumulative_injection_budget}
\end{equation}
\end{corollary}

Proposition~\ref{prop:finite_step_descent} provides finite-step protection of the primary objective under the stated smoothness and step-size conditions.
Corollary~\ref{cor:trajectory_budget} further shows that the admitted physics input cannot accumulate independently of the supervised optimization path.
These results do not constitute a global convergence guarantee for the complete feedback controller; proofs are provided in the supplementary material.

\subsection{Log-Domain Residual Feedback}
\label{subsec:pid}

The safe-cone guard regulates each update but does not determine how strongly physics should be emphasized over the full training trajectory.
CGTC adjusts the base weight using $q_t$, a validation statistic of the squared physics residual computed before applying $\lambda_t^{\mathrm{eff}}$.

For a residual-control setpoint $\tau$, the controller computes
\begin{equation}
\begin{aligned}
e_t
&=
\log
\frac{q_t+\varepsilon}
{\tau+\varepsilon},
\\
\mathbf x_t
&=
(\bar e_t,I_t,D_t)^\top
=
\mathcal F_\beta
(\mathbf x_{t-1},e_t),
\\
\Delta z_t^{\mathrm{PID}}
&=
\operatorname{sat}_{d_{\max}}
\bigl(
\mathbf K^\top\mathbf x_t
\bigr),
\qquad
\mathbf K=(K_p,K_i,K_d)^\top .
\end{aligned}
\label{eq:pid_control}
\end{equation}
The operator $\mathcal F_\beta$ applies exponential filtering, clipped integral accumulation, and backward differencing, while
$\operatorname{sat}_{d_{\max}}$ limits abrupt controller changes.

The setpoint $\tau$ is not the desired terminal residual.
Instead, it serves as a reference for regulating long-horizon physics pressure.
When $q_t>\tau$, the controller tends to strengthen physics regularization; when $q_t<\tau$, it avoids further increases that may damage the supervised solution.
Updating the log base weight $z_t$ makes changes to the base weight multiplicative. The log residual ratio reduces sensitivity to the absolute residual scale.
Thus, $\delta$ regulates the safe direction of physics injection at each step, whereas $\tau$ regulates its strength over the training trajectory.

\subsection{Event-Triggered Corrective Actions}
\label{subsec:feedback}

Residual progress alone cannot determine whether physics is producing unsafe optimization dynamics.
CGTC therefore monitors three complementary batch-level signals:
the gradient cosine
$c_b=\cos(\mathbf g_{s,b},\mathbf g_{p,b})$,
the relative gradient magnitude
$r_b=\|\mathbf g_{p,b}\|_2/
(\|\mathbf g_{s,b}\|_2+\varepsilon)$,
and the normalized descent margin
$m_b=\langle\mathbf g_{s,b},\mathbf u_b\rangle/
(\|\mathbf g_{s,b}\|_2^2+\varepsilon)$.

Their epoch-level aggregation and the resulting hazard action are
\begin{equation}
\begin{aligned}
\boldsymbol\xi_t
&=
\operatorname{Avg}_{b\in\mathcal B_t}
(c_b,r_b,m_b)^\top,
\\
s_t
&=
\|\Phi_\kappa(\boldsymbol\xi_t)\|_\infty,
\\
\bar s_t
&=
\beta_s s_t
+
(1-\beta_s)\bar s_{t-1},
\\
a_t
&=
Q\!\left(
\max\{s_t,\bar s_t\}
\right).
\end{aligned}
\label{eq:hazard_action}
\end{equation}
The operator $\Phi_\kappa$ maps clipped and normalized threshold violations to $[0,1]$, ensuring that
$h_t=\max(s_t,\bar s_t)\in[0,1]$.
The quantizer $Q$ returns pass ($\mathrm P$), attenuate ($\mathrm A$), or freeze ($\mathrm F$) according to thresholds
$\gamma_{\mathrm{lo}}$ and $\gamma_{\mathrm{hi}}$.
The current score permits an immediate response, while the EMA carries recent elevated scores into later epochs.

For $0\le\omega_{\min}\le\omega_{\max}$ and
$0<\gamma_{\mathrm{backoff}}<1$, the event-triggered action and log-weight update are
\begin{equation}
\begin{aligned}
\mathcal U(\mathrm P)
&=
\omega_{\max}
\Delta z_t^{\mathrm{PID}},
\\
\mathcal U(\mathrm A)
&=
\bigl[
\omega_{\max}
-
(\omega_{\max}-\omega_{\min})h_t
\bigr]
\\[-2pt]
&\qquad\cdot
\Delta z_t^{\mathrm{PID}},
\\
\mathcal U(\mathrm F)
&=
\log\gamma_{\mathrm{backoff}},
\\[2pt]
z_{t+1}
&=
\Pi_{[z_{\min},z_{\max}]}
\bigl(
z_t+\mathcal U(a_t)
\bigr),
\\
\lambda_{t+1}^{\mathrm{eff}}
&=
e^{z_{t+1}}r_{t+1}.
\end{aligned}
\label{eq:feedback_update}
\end{equation}
Under $\mathrm P$, CGTC applies the PID proposal with its maximum admissible gain.
Under $\mathrm A$, the proposal is continuously weakened according to the hazard score.
Under $\mathrm F$, CGTC backs off the base weight and suspends PID accumulation for a short recovery window.

Together, the safe-cone guard and temporal controller regulate rather than merely scalarize the physics objective.
Equations~\eqref{eq:safe_cone}--\eqref{eq:descent_guarantee} describe how the physics gradient is projected, capped, and safely injected at each step.
Equations~\eqref{eq:finite_step_descent}--\eqref{eq:feedback_update} extend this regulation across finite updates and the full training trajectory through cumulative budgeting, residual feedback, and event-triggered corrective actions.

\begin{table*}[!t]
\centering
\small
\renewcommand{\arraystretch}{1.00}
\begin{tabularx}{\textwidth}{@{}l@{\hspace{1pt}}|@{\hspace{1pt}}l@{\hspace{1pt}}|@{\hspace{1pt}}Y@{\hspace{2pt}}Y@{\hspace{2pt}}Y@{\hspace{2pt}}Y@{\hspace{2pt}}Y@{\hspace{2pt}}Y@{}}
\toprule
\textbf{Backbone}
& \textbf{Method}
& \textbf{Min $\epsilon$}\dirdown
& \textbf{V-MAE}\dirdown
& \textbf{P-MAE}\dirdown
& \textbf{$L_p^{95}$}\dirdown
& \textbf{JSD}\dirdown
& \textbf{Status} \\
\midrule

\rowcolor{gray!10}
\cellcolor{white}\multirow{12}{*}{\textbf{PointNet++}}
& Supervised
& 0\%
& $0.0576\compactstd{0.0005}$
& $0.0642\compactstd{0.0003}$
& $593.63\compactstd{6.33}$
& $0.0086\compactstd{0.0011}$
& Stable \\
\cmidrule(l){2-8}

& Fixed PINN {\scriptsize (JCP 2019)}
& 100\%
& $0.1149\compactstd{0.0010}$
& $0.0767\compactstd{0.0016}$
& $53.89\compactstd{3.59}$
& $0.1250\compactstd{0.0087}$
& Degraded \\

& Ada. PINN {\scriptsize (Neur.comp. 2022)}
& \compactsecond{75\%}
& \compactsecond{0.0985\compactstd{0.0014}}
& $0.0737\compactstd{0.0002}$
& $131.06\compactstd{4.42}$
& \compactsecond{0.0566\compactstd{0.0017}}
& Degraded \\

& Uncertainty {\scriptsize (CVPR 2018)}
& Infeasible
& $0.1425\compactstd{0.0003}$
& $0.1016\compactstd{0.0022}$
& $0.69\compactstd{0.11}$
& $0.1876\compactstd{0.0140}$
& Collapsed \\

& FAMO {\scriptsize (NeurIPS 2023)}
& Infeasible
& $0.1662\compactstd{0.0206}$
& $0.1856\compactstd{0.0054}$
& \compactbest{0.00\compactstd{0.00}}
& $0.6276\compactstd{0.0353}$
& Collapsed \\

& GradNorm {\scriptsize (ICML 2018)}
& Infeasible
& $0.1459\compactstd{0.0002}$
& $0.1405\compactstd{0.0073}$
& $0.65\compactstd{0.29}$
& $0.5216\compactstd{0.0082}$
& Collapsed \\

& PCGrad {\scriptsize (NeurIPS 2020)}
& Infeasible
& $0.1216\compactstd{0.0006}$
& \compactbest{0.0690\compactstd{0.0012}}
& $16.71\compactstd{2.46}$
& $0.1550\compactstd{0.0053}$
& Collapsed \\

& CAGrad {\scriptsize (NeurIPS 2021)}
& 100\%
& $0.1147\compactstd{0.0015}$
& $0.0757\compactstd{0.0020}$
& $55.35\compactstd{1.86}$
& $0.1202\compactstd{0.0081}$
& Degraded \\

& GradAlign {\scriptsize (NeurIPS 2025)}
& 100\%
& $0.1145\compactstd{0.0013}$
& $0.0751\compactstd{0.0008}$
& $57.19\compactstd{2.83}$
& $0.1234\compactstd{0.0048}$
& Degraded \\

& ConFIG {\scriptsize (ICLR 2025)}
& Infeasible
& $0.1413\compactstd{0.0003}$
& $0.0752\compactstd{0.0020}$
& \compactsecond{0.25\compactstd{0.18}}
& $0.1665\compactstd{0.0092}$
& Collapsed \\

& DCGD {\scriptsize (NeurIPS 2024)}
& 100\%
& $0.1146\compactstd{0.0010}$
& $0.0767\compactstd{0.0022}$
& $51.46\compactstd{2.62}$
& $0.1194\compactstd{0.0036}$
& Degraded \\

& \textbf{CGTC} {\scriptsize (Ours)}
& \compactbest{20\%}
& \compactbest{0.0686\compactstd{0.0007}}
& \compactsecond{0.0715\compactstd{0.0011}}
& $483.96\compactstd{44.55}$
& \compactbest{0.0121\compactstd{0.0020}}
& \textbf{Stable} \\

\midrule

\rowcolor{gray!10}
\cellcolor{white}\multirow{12}{*}{\textbf{DGCNN}}
& Supervised
& 0\%
& $0.0611\compactstd{0.0005}$
& $0.0628\compactstd{0.0008}$
& $560.37\compactstd{8.27}$
& $0.0090\compactstd{0.0010}$
& Stable \\
\cmidrule(l){2-8}

& Fixed PINN {\scriptsize (JCP 2019)}
& 75\%
& $0.1069\compactstd{0.0007}$
& $0.0711\compactstd{0.0015}$
& $56.84\compactstd{1.60}$
& $0.0982\compactstd{0.0082}$
& Degraded \\

& Ada. PINN {\scriptsize (Neur.comp. 2022)}
& \compactsecond{40\%}
& \compactsecond{0.0855\compactstd{0.0007}}
& $0.0660\compactstd{0.0012}$
& $154.11\compactstd{2.50}$
& \compactsecond{0.0311\compactstd{0.0017}}
& Stable \\

& Uncertainty {\scriptsize (CVPR 2018)}
& Infeasible
& $0.1419\compactstd{0.0006}$
& $0.0810\compactstd{0.0027}$
& $0.59\compactstd{0.22}$
& $0.1632\compactstd{0.0129}$
& Collapsed \\

& FAMO {\scriptsize (NeurIPS 2023)}
& Infeasible
& $0.1484\compactstd{0.0019}$
& $0.1909\compactstd{0.0024}$
& \compactbest{0.00\compactstd{0.00}}
& $0.5932\compactstd{0.0071}$
& Collapsed \\

& GradNorm {\scriptsize (ICML 2018)}
& Infeasible
& $0.1458\compactstd{0.0002}$
& $0.0894\compactstd{0.0047}$
& \compactsecond{0.21\compactstd{0.09}}
& $0.5844\compactstd{0.0021}$
& Collapsed \\

& PCGrad {\scriptsize (NeurIPS 2020)}
& 100\%
& $0.1219\compactstd{0.0008}$
& $0.0692\compactstd{0.0020}$
& $16.31\compactstd{0.28}$
& $0.1572\compactstd{0.0104}$
& Degraded \\

& CAGrad {\scriptsize (NeurIPS 2021)}
& 75\%
& $0.1069\compactstd{0.0008}$
& $0.0695\compactstd{0.0011}$
& $57.04\compactstd{1.08}$
& $0.1015\compactstd{0.0057}$
& Degraded \\

& GradAlign {\scriptsize (NeurIPS 2025)}
& 75\%
& $0.1067\compactstd{0.0008}$
& $0.0693\compactstd{0.0016}$
& $58.21\compactstd{1.91}$
& $0.0909\compactstd{0.0014}$
& Degraded \\

& ConFIG {\scriptsize (ICLR 2025)}
& Infeasible
& $0.1396\compactstd{0.0035}$
& \compactsecond{0.0651\compactstd{0.0019}}
& $0.24\compactstd{0.21}$
& $0.1659\compactstd{0.0092}$
& Collapsed \\

& DCGD {\scriptsize (NeurIPS 2024)}
& 75\%
& $0.1069\compactstd{0.0009}$
& $0.0682\compactstd{0.0011}$
& $57.59\compactstd{1.33}$
& $0.0890\compactstd{0.0042}$
& Degraded \\

& \textbf{CGTC} {\scriptsize (Ours)}
& \compactbest{20\%}
& \compactbest{0.0732\compactstd{0.0005}}
& \compactbest{0.0635\compactstd{0.0014}}
& $229.67\compactstd{4.29}$
& \compactbest{0.0203\compactstd{0.0016}}
& \textbf{Stable} \\

\bottomrule
\end{tabularx}

\caption{\textbf{Main comparison on the public Aneumo benchmark using PointNet++ and DGCNN.}
V-MAE and P-MAE denote velocity and pressure mean absolute errors. Status denotes the
modal seed-level outcome. Best and second-best results among physics-regularized
methods are marked in bold and underlined, respectively.}
\label{tab:main_indomain}
\end{table*}

\section{Experiments and Analysis}
\label{sec:experiments}

\providecommand{\res}[2]{\makecell[c]{#1\\{\scriptsize$\pm$#2}}}
\providecommand{\resbest}[2]{\makecell[c]{\textbf{#1}\\{\scriptsize$\mathbf{\pm #2}$}}}
\providecommand{\secondmark}[1]{\sbox{\secondbestbox}{#1}\makebox[\wd\secondbestbox][c]{\rlap{\smash{\raisebox{-0.42ex}{\hspace*{0.11\wd\secondbestbox}\rule{0.78\wd\secondbestbox}{0.24pt}}}}\usebox{\secondbestbox}}}
\providecommand{\ressecond}[2]{\makecell[c]{#1\\{\scriptsize\secondmark{$\pm$#2}}}}
\providecommand{\resinline}[2]{\ensuremath{#1{\pm}#2}}
\providecommand{\resbold}[2]{\ensuremath{\mathbf{#1{\pm}#2}}}
\providecommand{\compactstd}[1]{{\scriptstyle\pm #1}}
\providecommand{\compactbest}[1]{\ensuremath{\mathbf{#1}}}
\providecommand{\compactsecond}[1]{\secondmark{\ensuremath{#1}}}
\providecommand{\best}[1]{\textbf{#1}}
\providecommand{\second}[1]{\secondmark{#1}}
\providecommand{\dirdown}{\hspace{0.2pt}\makebox[0pt][l]{\raisebox{0.18ex}{$\scriptscriptstyle\downarrow$}}}
\providecommand{\dirup}{\hspace{0.2pt}\makebox[0pt][l]{\raisebox{0.18ex}{$\scriptscriptstyle\uparrow$}}}
\providecommand{\supervisedrule}{\specialrule{0.4pt}{0pt}{0pt}}
\providecommand{\sens}[2]{\makecell[c]{#1\\/#2}}
\providecommand{\one}[1]{#1}

\subsection{Experimental Setup}
\label{subsec:setup}

\paragraph{Aneumo and original comparison.}
We predict CFD pressure and velocity from 4096-point vascular clouds using DGCNN and PointNet++. CFD targets solve the steady incompressible Navier--Stokes equations, and the auxiliary objective penalizes a pointwise continuity residual.
The five-seed comparison in Table~\ref{tab:main_indomain} follows the original protocol: CGTC starts from supervised weights, while the physics baselines train jointly from random initialization. We fix hyperparameters selected in-domain for the additional backbone and anatomy evaluations.
Baselines include supervised training, Fixed PINN~\cite{raissi2019physics}, Adaptive PINN~\cite{heydari2022softadapt,xiang2022self}, Uncertainty~\cite{kendall2018multi}, FAMO~\cite{liu2023famo}, GradNorm~\cite{chen2018gradnorm}, PCGrad~\cite{yu2020gradient}, CAGrad~\cite{liu2021conflict}, GradAlign~\cite{wang2025gradient}, ConFIG~\cite{liu2025config}, and DCGD~\cite{hwang2024dual}.

\paragraph{Matched-budget DGCNN comparisons.}
For each task and seed, all warm starts load the same supervised Stage~1 checkpoint selected by validation MAE. Stage~1 uses early stopping with a 50-epoch minimum, patience~30, and a $10^{-5}$ improvement threshold. Warm starts reset optimizer, scheduler, and method states and run 100 more epochs. Cold starts use random weights and enable physics from epoch one where applicable. They match the actual Stage~1 duration plus 100 epochs and reset states at the same boundary.

The added Aneumo comparison uses 864 development files and 216 held-out test files. Per-case min--max scaling uses sampled target ranges, including at test time. CGTC uses the residual-feedback setpoint $\tau=0.18$. Test $L_p^{95}$ pools absolute divergence in physical coordinates.

\paragraph{Controlled PDEs.}
Advection, reaction--diffusion, Burgers, and Allen--Cahn each have 500 generated periodic cases. Solutions use Fourier formulas for advection and a Fourier pseudospectral solver for the nonlinear equations. DGCNN predicts the scalar solution at all 4096 labeled points on a $64\times64$ space--time grid, given initial data and equation parameters. Each equation uses 400 development cases and 100 held-out test cases. CGTC sets $\tau$ to half the residual feedback statistic $q_t$ measured at the anchor. The Burgers cold start retains this setpoint. Both comparisons use 4096 physics queries per case, batch size~8, and AdamW with a cosine learning rate from $10^{-4}$ to $10^{-5}$ over a 250-epoch schedule horizon.

\paragraph{Metrics.}
We report normalized velocity and pressure MAE on Aneumo and normalized scalar-solution MAE on the controlled PDEs. $L_p^{95}$ is the pooled 95th percentile of absolute test residuals for the corresponding equation.
On Aneumo, JSD compares normalized velocity-magnitude distributions, and $M_{0.2}$ is the fraction of predicted normalized magnitudes below $0.2$. A run is \emph{Stable} if $\mathrm{JSD}\le0.05$ and $M_{0.2}\le0.10$, \emph{Collapsed} if $\mathrm{JSD}>0.20$ or $M_{0.2}>0.30$, and \emph{Degraded} otherwise. A method is feasible at budget $\epsilon$ if it is non-collapsed and its relative V-MAE increase over supervision alone is at most $\epsilon$. The main table reports the smallest feasible budget and the modal status across seeds.

\subsection{Main Results}
\label{subsec:dgcnn_main}
\begin{figure*}[ht]
    \centering
    \includegraphics[width=\textwidth
    ]{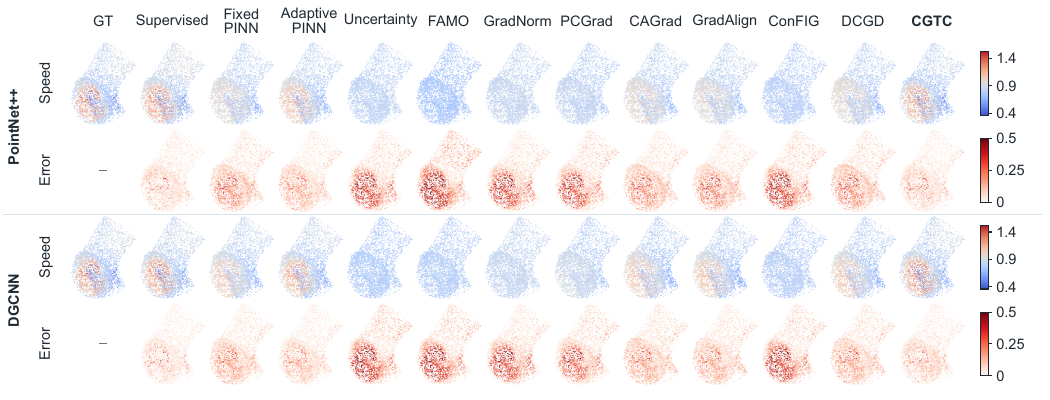}
    \caption{\textbf{Qualitative comparison on DGCNN and PointNet++.}Normalized velocity-magnitude predictions and corresponding absolute-error maps show that CGTC better preserves the principal flow structures while mitigating flow-field collapse.}
    \label{fig:fig3}
\end{figure*}

\paragraph{Original Aneumo comparison.}
On DGCNN, several baselines reach sub-unit residuals with much higher V-MAE (Figure~\ref{fig:fig3}). Relative to supervised training, CGTC lowers $L_p^{95}$ by $59.0\%$ with a $19.8\%$ V-MAE increase. Relative to Adaptive PINN, CGTC lowers V-MAE by $14.4\%$ and JSD by $34.7\%$ and halves the minimum feasible budget to $20\%$. On PointNet++, CGTC is Stable at a $20\%$ budget, and the other physics methods are Degraded or Collapsed (Table~\ref{tab:main_indomain}).

\paragraph{Warm and cold starts at matched total epochs.}
Table~\ref{tab:matched_starts} compares shared-anchor warm starts with cold starts at matched total epochs. On Aneumo, CGTC was Stable in all three seeds under both protocols. Fixed PINN and PCGrad were Degraded in all three. Both reached lower $L_p^{95}$ at higher V-MAE and JSD. From the shared anchor, CGTC reduced $L_p^{95}$ by $53.4\%$ at an $11.9\%$ increase in V-MAE over supervised continuation, averaged over paired seeds. The cold start increased CGTC's V-MAE from $0.0756$ to $0.0769$ and decreased $L_p^{95}$ from $254.79$ to $235.74$. JSD was $0.0234$ with the warm start and $0.0240$ with the cold start. On Burgers, CGTC reduced $L_p^{95}$ from $3.05$ to $2.07$ with a warm start and from $2.98$ to $1.73$ with a cold start, relative to supervised training. The corresponding scalar MAEs stayed close to the supervised values. Fixed PINN and PCGrad reached lower $L_p^{95}$ at substantially higher scalar MAE.

\begin{table}[t]
\centering
\small
\setlength{\tabcolsep}{2pt}
\begin{tabular*}{\columnwidth}{@{\extracolsep{\fill}}lrrrrrr@{}}
\toprule
 & \multicolumn{3}{c}{Warm start} & \multicolumn{3}{c}{Cold start}\\
\cmidrule(lr){2-4}\cmidrule(l){5-7}
Method & MAE & $L_p^{95}$ & JSD & MAE & $L_p^{95}$ & JSD\\
\midrule
\multicolumn{7}{@{}l}{\textit{Aneumo}}\\
Supervised & 0.0676 & 547.34 & 0.0118 & 0.0676 & 546.48 & 0.0122\\
Fixed PINN & 0.0960 & 90.31 & 0.0729 & 0.0980 & 77.23 & 0.0694\\
PCGrad & 0.1282 & 1.82 & 0.1898 & 0.1357 & 2.28 & 0.1770\\
\textbf{CGTC} & 0.0756 & 254.79 & 0.0234 & 0.0769 & 235.74 & 0.0240\\
\midrule
\multicolumn{7}{@{}l}{\textit{Burgers}}\\
Supervised & 0.0280 & 3.05 & 0.0061 & 0.0254 & 2.98 & 0.0046\\
Fixed PINN & 0.1067 & 0.20 & 0.4769 & 0.1157 & 0.01 & 0.6065\\
PCGrad & 0.0745 & 0.60 & 0.2407 & 0.0661 & 0.66 & 0.1309\\
\textbf{CGTC} & 0.0273 & 2.07 & 0.0088 & 0.0243 & 1.73 & 0.0086\\
\bottomrule
\end{tabular*}
\caption{\textbf{Warm and cold starts at matched total epochs.}
Three-seed test means. MAE is V-MAE on Aneumo and normalized scalar MAE on Burgers. JSD uses normalized velocity magnitudes and scalar solutions, respectively.}
\label{tab:matched_starts}
\end{table}

\paragraph{Four controlled PDE benchmarks.}
From the shared anchors, CGTC reduced $L_p^{95}$ by $21.8$--$32.0\%$ relative to supervised continuation at the same budget. Normalized scalar MAE decreased on advection, Burgers, and Allen--Cahn and rose by $1.4\%$ on reaction--diffusion, where CGTC reduced $L_p^{95}$ by $24.0\%$ (Table~\ref{tab:controlled_pdes}).

\begin{table}[t]
\centering
\small
\setlength{\tabcolsep}{3pt}
\begin{tabular}{@{}lrrrr@{}}
\toprule
PDE & Supervised & \textbf{CGTC} & $\Delta$MAE & $L_p^{95}$ drop\\
\midrule
Advection & 0.0474/3.2366 & 0.0445/2.5301 & $-6.1\%$ & $21.8\%$\\
\makecell[l]{Reaction-\\diffusion} & 0.0265/1.3013 & 0.0269/0.9882 & $+1.4\%$ & $24.0\%$\\
Burgers & 0.0280/3.0488 & 0.0273/2.0695 & $-3.5\%$ & $32.0\%$\\
Allen--Cahn & 0.0252/1.1390 & 0.0225/0.8443 & $-10.9\%$ & $26.0\%$\\
\bottomrule
\end{tabular}
\caption{\textbf{Four controlled PDEs with shared anchors.}
Method columns give three-seed test means for normalized scalar MAE/$L_p^{95}$ after 100 epochs. Changes are paired against supervised continuation from the same anchors.}
\label{tab:controlled_pdes}
\end{table}

\paragraph{Flow fields and computational cost.}
Across five additional backbones, CGTC changes V-MAE by $-7.3\%$ to $+3.1\%$ and lowers $L_p^{95}$ by $16.5$--$52.8\%$. It improves V-MAE in all six backbone--anatomy combinations and $L_p^{95}$ in five. On ICA stenosis, residuals fall by $23.3\%$ on DGCNN and $30.4\%$ on PointNet++, with both outcomes Degraded. On DGCNN, CGTC is Stable in all five seeds and takes $2.54\pm0.04$ hours, $1.34\times$ the supervised run (Table~\ref{tab:dgcnn_cost}). It adds $0.64$ hours, versus $0.94$--$5.74$ for the selected gradient-modulation baselines. The supplement gives further backbone, anatomy, steady-flow PDE, and timing results.

\begin{table}[t]
\centering
\small
\renewcommand{\arraystretch}{1.08}
\begin{tabular}{@{}L{0.18\columnwidth}@{\hspace{1pt}}|@{\hspace{1pt}}C{0.145\columnwidth}@{\hspace{2pt}}C{0.145\columnwidth}@{\hspace{2pt}}C{0.18\columnwidth}@{\hspace{2pt}}C{0.16\columnwidth}@{\hspace{2pt}}C{0.14\columnwidth}@{}}
\toprule[1.4pt]
\mbox{\textbf{Method}} &
\mbox{\textbf{V-MAE}\dirdown} &
\mbox{\textbf{JSD}\dirdown} &
\mbox{\textbf{$L_p^{95}$}\dirdown} &
\mbox{\textbf{Train}\dirdown} &
\mbox{\textbf{Cost}\dirdown} \\
\midrule
\rowcolor{gray!10}
Supervised & \res{0.0611}{0.0005} & \res{0.0090}{0.0010} & \res{560.37}{8.27} & \res{1.90}{0.24} & 1.00x \\
\supervisedrule
GradNorm & \res{0.1458}{0.0002} & \res{0.5844}{0.0021} & \resbest{0.21}{0.09} & \res{3.66}{0.44} & 1.93x \\
PCGrad & \res{0.1219}{0.0008} & \res{0.1572}{0.0104} & \res{16.31}{0.28} & \ressecond{2.84}{0.56} & \second{1.50x} \\
CAGrad & \res{0.1069}{0.0008} & \res{0.1015}{0.0057} & \res{57.04}{1.08} & \res{3.98}{0.35} & 2.10x \\
GradAlign & \ressecond{0.1067}{0.0008} & \res{0.0909}{0.0014} & \res{58.21}{1.91} & \res{5.59}{1.79} & 2.95x \\
ConFIG & \res{0.1396}{0.0035} & \res{0.1659}{0.0092} & \ressecond{0.24}{0.21} & \res{7.64}{1.46} & 4.03x \\
DCGD & \res{0.1069}{0.0009} & \ressecond{0.0890}{0.0042} & \res{57.59}{1.33} & \res{6.63}{2.90} & 3.50x \\
\textbf{CGTC} {\scriptsize (Ours)} &
\resbest{0.0732}{0.0005} &
\resbest{0.0203}{0.0016} &
\res{229.67}{4.29} &
\resbest{2.54}{0.04} &
\best{1.34x} \\
\bottomrule[1.4pt]
\end{tabular}
\caption{\textbf{DGCNN wall-clock cost.}
Cost is normalized by supervised-only DGCNN training time.}
\label{tab:dgcnn_cost}
\end{table}

\paragraph{Ablation study.}
In Table~\ref{tab:ablation}, removing projection lowers V-MAE but raises $L_p^{95}$ from $229.67$ to $341.10$. A fixed weight lowers $L_p^{95}$ to $132.69$ while raising V-MAE from $0.0732$ to $0.0843$ and JSD from $0.0203$ to $0.0381$. Removing conflict feedback or backoff raises $L_p^{95}$ to $493.70$ or $526.54$, respectively. Removing PID attenuation increases the residual standard deviation from $4.29$ to $117.36$.

\begin{table}[t]
\centering
\small
\renewcommand{\arraystretch}{1.08}
\begin{tabular}{@{}L{0.280\linewidth}@{\hspace{0.7pt}}|@{\hspace{0.7pt}}C{0.220\linewidth}@{\hspace{1.4pt}}C{0.250\linewidth}@{\hspace{1.4pt}}C{0.220\linewidth}@{}}
\toprule[1.4pt]
\mbox{\textbf{Variant}} &
\mbox{\textbf{V-MAE} $\downarrow$} &
\mbox{\textbf{$L_p^{95}$} $\downarrow$} &
\mbox{\textbf{JSD} $\downarrow$} \\
\midrule

\rowcolor{gray!10}
Supervised
& \res{0.0611}{0.0005}
& \res{560.37}{8.27}
& \res{0.0090}{0.0010} \\

\supervisedrule

{\bfseries\boldmath CGTC} {\scriptsize (Ours)}
& {\bfseries\boldmath \res{0.0732}{0.0005}}
& {\bfseries\boldmath \res{229.67}{4.29}}
& {\bfseries\boldmath \res{0.0203}{0.0016}} \\

\makecell[c]{w/o log-PID\\(fixed $\lambda$)}
& \res{0.0843}{0.0005}
& \res{132.69}{2.45}
& \res{0.0381}{0.0012} \\

\makecell[c]{w/o conflict\\feedback}
& \res{0.0686}{0.0007}
& \res{493.70}{47.65}
& \res{0.0100}{0.0005} \\

\makecell[c]{w/o safety\\projection}
& \res{0.0658}{0.0007}
& \res{341.10}{9.39}
& \res{0.0123}{0.0015} \\

\makecell[c]{w/o PID\\attenuation}
& \res{0.0670}{0.0007}
& \res{382.34}{117.36}
& \res{0.0106}{0.0029} \\

w/o freeze
& \res{0.0675}{0.0009}
& \res{309.64}{11.28}
& \res{0.0136}{0.0016} \\

w/o backoff
& \res{0.0683}{0.0007}
& \res{526.54}{13.39}
& \res{0.0103}{0.0006} \\

\bottomrule[1.4pt]
\end{tabular}

\caption{\textbf{DGCNN ablation.} Mean and standard deviation over five seeds.}
\label{tab:ablation}
\end{table}

\begin{table}[t]
\centering
\small
\renewcommand{\arraystretch}{1.04}
\begin{tabular}{@{}C{0.070\linewidth}@{\hspace{0pt}}|@{\hspace{0pt}}C{0.186\linewidth}@{\hspace{0pt}}C{0.186\linewidth}@{\hspace{0pt}}C{0.186\linewidth}@{\hspace{0pt}}C{0.186\linewidth}@{\hspace{0pt}}C{0.186\linewidth}@{}}
\toprule[1.4pt]
\textbf{$\delta/\tau$} &
\textbf{0.06} &
\textbf{0.09} &
\textbf{0.12} &
\textbf{0.18} &
\textbf{0.24} \\
\midrule
0.00 & 0.0671 & 0.0675 & 0.0679 & 0.0688 & 0.0681 \\
0.02 & 0.0684 & 0.0683 & 0.0684 & 0.0683 & 0.0677 \\
0.05 & 0.0678 & 0.0679 & 0.0686 & 0.0679 & 0.0679 \\
\textbf{0.10} & 0.0673 & 0.0670 & 0.0671 & \textbf{0.0668} & 0.0666 \\
0.20 & 0.0657 & 0.0657 & 0.0655 & 0.0656 & 0.0655 \\
\bottomrule[1.4pt]
\end{tabular}
\caption{\textbf{DGCNN sensitivity to $\delta$ and $\tau$.}
Cells report five-seed mean validation V-MAE using checkpoints selected independently within each seed; bold marks the operating point used in the main experiments.}
\label{tab:param_sensitivity}
\end{table}

\begin{figure}[!t]
 \centering
 \includegraphics[width=0.95\columnwidth]{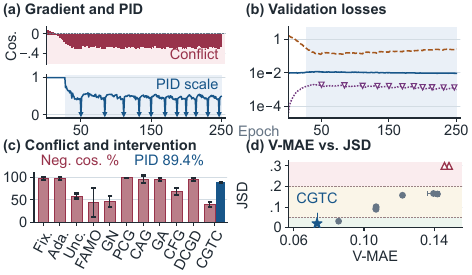}
\caption{\textbf{DGCNN training-trace and control evidence.}
(a) Gradient-cosine diagnostics and the admitted physics scale during Stage~2.
(b) Supervised V-MAE, raw physics loss, and the PID-damped physics contribution.
(c) Negative-cosine and intervention rates across methods.
(d) Stability-constrained V-MAE--JSD trade-off.}
 \label{fig:fig4}
\end{figure}

\paragraph{Sensitivity and training dynamics.}
Across the 25 settings in Table~\ref{tab:param_sensitivity}, five-seed validation V-MAE spans $0.0655$--$0.0688$. We use $\delta=0.10$ and $\tau=0.18$ for Aneumo. The former preserves $90\%$ of the first-order supervised descent margin for the guarded direction. In Figure~\ref{fig:fig4}, the PID scale decreases as the mean gradient cosine turns negative, and the weighted physics loss stays below the raw continuity residual. Across five seeds, the epoch logs record PID damping or a freeze in $89.4\%$ of epochs. The selected CGTC checkpoints have low V-MAE and JSD.

\paragraph{Limitations.}
On Aneumo, CGTC takes $14.5\%$ longer per training step than Fixed PINN at 125.1 versus 109.3~ms. Peak allocated GPU memory rises by $26.5\%$ from 2.45 to 3.10~GiB. Warm starts require a viable supervised anchor. CGTC needs tolerances calibrated to each PDE scale. Near stiff Burgers shocks, the controller may suppress physics-gradient injection to protect MAE, limiting residual reduction.

\section{Conclusion}
\label{sec:conclusion}

We introduced CGTC, a lightweight \emph{training-time control strategy} that stabilizes physics-regularized vascular point-cloud learning by regulating the long-horizon influence of stiff auxiliary objectives.
Future work will study alternative priority policies and broader multi-physics and multi-task settings under more diverse distribution shifts.

\section*{Acknowledgments}
This work was supported by the National Natural Science Foundation of China (grant Nos. 82225024 and 82530065), the Fundamental Research Funds for the Central Universities (project number YG2024LC08), the National Natural Science Foundation of China (No. T2600288), the Innovative Drugs and Medical Devices Application Demonstration Program of the Science and Technology Commission of Shanghai Municipality (24SF1903900), the Oriental Young Talents Team Project (TD2025013), and ``Yunji Plan'' of the College of Health Science and Technology, Shanghai Jiao Tong University School of Medicine (KJ2-0101-25-7263).

\bibliography{references}

@inproceedings{sener2018multi,
  title = {Multi-Task Learning as Multi-Objective Optimization},
  author = {Sener, Ozan and Koltun, Vladlen},
  booktitle = {Advances in Neural Information Processing Systems (NeurIPS)},
  year = {2018},
  volume = {31}
}

@inproceedings{kendall2018multi,
  title = {Multi-Task Learning Using Uncertainty to Weigh Losses for Scene Geometry and Semantics},
  author = {Kendall, Alex and Gal, Yarin and Cipolla, Roberto},
  booktitle = {Proceedings of the IEEE Conference on Computer Vision and Pattern Recognition (CVPR)},
  year = {2018},
  pages = {7482--7491},
  doi = {10.1109/CVPR.2018.00781}
}

@inproceedings{chen2018gradnorm,
  title = {{G}rad{N}orm: Gradient Normalization for Adaptive Loss Balancing in Deep Multitask Networks},
  author = {Chen, Zhao and Badrinarayanan, Vijay and Lee, Chen-Yu and Rabinovich, Andrew},
  booktitle = {Proceedings of the 35th International Conference on Machine Learning (ICML)},
  pages = {794--803},
  year = {2018}
}

@article{heydari2022softadapt,
  title = {{SoftAdapt}: Techniques for Adaptive Loss Weighting of Neural Networks with Multi-Part Loss Functions},
  author = {Heydari, A. Ali and Thompson, Craig A. and Mehmood, Asif},
  journal = {Future Internet},
  volume = {14},
  number = {12},
  pages = {364},
  year = {2022},
  publisher = {MDPI}
}

@article{xiang2022self,
  title = {Self-adaptive loss balanced Physics-informed neural networks},
  author = {Xiang, Zixue and Peng, Wei and Liu, Xu and Yao, Wen},
  journal = {Neurocomputing},
  year = {2022},
  volume = {496},
  pages = {11--34}
}

@article{li2022dynamic,
  title = {Dynamic Weight Strategy of Physics-Informed Neural Networks for the 2D {Navier}--{Stokes} Equations},
  author = {Li, Shirong and Feng, Xinlong},
  journal = {Entropy},
  year = {2022},
  volume = {24},
  number = {9},
  pages = {1254}
}

@article{lu2023nsga,
  title = {{NSGA-PINN}: A Multi-Objective Optimization Method for Physics-Informed Neural Network Training},
  author = {Lu, Binghang and Moya, Christian and Lin, Guang},
  journal = {Algorithms},
  volume = {16},
  number = {4},
  pages = {194},
  year = {2023},
  publisher = {MDPI}
}

@article{vemuri2023gradient,
  title = {Gradient Statistics-Based Multi-Objective Optimization in Physics-Informed Neural Networks},
  author = {Vemuri, S. K. and Denzler, J.},
  journal = {Sensors},
  year = {2023},
  volume = {23},
  number = {21},
  pages = {8665}
}

@inproceedings{yu2020gradient,
  title = {Gradient Surgery for Multi-Task Learning},
  author = {Yu, Tianhe and Kumar, Saurabh and Gupta, Abhishek and Levine, Sergey and Hausman, Karol and Finn, Chelsea},
  booktitle = {Advances in Neural Information Processing Systems (NeurIPS)},
  year = {2020},
  volume = {33},
  pages = {5824--5836}
}

@inproceedings{liu2021conflict,
  title = {Conflict-Averse Gradient Descent for Multi-Task Learning},
  author = {Liu, Bo and Liu, Xingchao and Jin, Xiaojie and Stone, Peter and Liu, Qiang},
  booktitle = {Advances in Neural Information Processing Systems (NeurIPS)},
  year = {2021},
  volume = {34},
  pages = {18878--18890}
}

@article{raissi2019physics,
  title = {Physics-informed neural networks: A deep learning framework for solving forward and inverse problems involving nonlinear partial differential equations},
  author = {Raissi, Maziar and Perdikaris, Paris and Karniadakis, George E},
  journal = {Journal of Computational Physics},
  year = {2019},
  volume = {378},
  pages = {686--707}
}

@article{wang2021understanding,
  title = {Understanding and Mitigating Gradient Pathologies in Physics-Informed Neural Networks},
  author = {Wang, Sifan and Teng, Yujun and Perdikaris, Paris},
  journal = {SIAM Journal on Scientific Computing},
  year = {2021},
  volume = {43},
  number = {5},
  pages = {A3055--A3081}
}

@inproceedings{krishnapriyan2021characterizing,
  title = {Characterizing Possible Failure Modes in Physics-Informed Neural Networks},
  author = {Krishnapriyan, Aditi S and Gholami, Amir and Zhe, Shandian and Kirby, Robert M and Mahoney, Michael W},
  booktitle = {Advances in Neural Information Processing Systems (NeurIPS)},
  year = {2021},
  volume = {34},
  pages = {26548--26560}
}

@article{wang2022when,
  title = {When and why {PINNs} fail to train: A neural tangent kernel perspective},
  author = {Wang, Sifan and Yu, Xinling and Perdikaris, Paris},
  journal = {Journal of Computational Physics},
  year = {2022},
  volume = {449},
  pages = {110768}
}

@article{wang2022respecting,
  title = {Respecting causality is all you need for training physics-informed neural networks},
  author = {Wang, Sifan and Sankaran, Shyam and Perdikaris, Paris},
  journal = {Computer Methods in Applied Mechanics and Engineering},
  volume = {398},
  pages = {115206},
  year = {2022},
  publisher = {Elsevier}
}

@inproceedings{wang2025gradient,
  title = {Gradient Alignment in Physics-Informed Neural Networks: A Second-Order Optimization Perspective},
  author = {Wang, Sifan and Bhartari, Ananyae Kumar and Li, Bowen and Perdikaris, Paris},
  booktitle = {Advances in Neural Information Processing Systems (NeurIPS)},
  year = {2025},
  volume = {38},
  doi = {10.52202/085713-5615}
}

@inproceedings{hwang2024dual,
  title = {Dual Cone Gradient Descent for Training Physics-Informed Neural Networks},
  author = {Hwang, Youngsik and Lim, Dong-Young},
  booktitle = {Advances in Neural Information Processing Systems (NeurIPS)},
  year = {2024},
  volume = {37}
}

@inproceedings{wu2024ropinn,
  title = {{RoPINN}: Region Optimized Physics-Informed Neural Networks},
  author = {Wu, Haixu and Luo, Huakun and Ma, Yuezhou and Wang, Jianmin and Long, Mingsheng},
  booktitle = {Advances in Neural Information Processing Systems (NeurIPS)},
  year = {2024},
  volume = {37}
}

@inproceedings{liu2025config,
  title = {{ConFIG}: Towards Conflict-free Training of Physics Informed Neural Networks},
  author = {Liu, Qiang and Chu, Mengyu and Thuerey, Nils},
  booktitle = {International Conference on Learning Representations (ICLR)},
  year = {2025}
}

@inproceedings{hao2024pinnacle,
  title = {{PINNacle}: A Comprehensive Benchmark of Physics-Informed Neural Networks for Solving {PDEs}},
  author = {Hao, Zhongkai and Yao, Jiachen and Su, Chang and Su, Hang and Wang, Ziao and Lu, Fanzhi and others},
  booktitle = {Advances in Neural Information Processing Systems (NeurIPS)},
  year = {2024},
  volume = {37}
}

@inproceedings{li2021fourier,
  title = {{Fourier} Neural Operator for Parametric Partial Differential Equations},
  author = {Li, Zongyi and Kovachki, Nikola and Azizzadenesheli, Kamyar and Liu, Burigede and others},
  booktitle = {International Conference on Learning Representations (ICLR)},
  year = {2021}
}

@article{lu2021learning,
  title = {Learning nonlinear operators via {DeepONet} based on the universal approximation theorem of operators},
  author = {Lu, Lu and Jin, Pengzhan and Pang, Guofei and Zhang, Zhongqiang and Karniadakis, George Em},
  journal = {Nature Machine Intelligence},
  year = {2021},
  volume = {3},
  number = {3},
  pages = {218--229}
}

@inproceedings{cho2023separable,
  title = {Separable Physics-Informed Neural Networks},
  author = {Cho, Junwoo and Nam, Seungtae and Yang, Hyunmo and Yun, Seok-Bae and Hong, Youngjoon and Park, Eunbyung},
  booktitle = {Advances in Neural Information Processing Systems (NeurIPS)},
  year = {2023},
  volume = {36}
}

@inproceedings{bischof2025hypino,
  title = {{HyPINO}: Multi-Physics Neural Operators via {HyperPINNs} and the Method of Manufactured Solutions},
  author = {Bischof, Rafael and Piovar{\v{c}}i, Michal and Kraus, Michael A. and Mishra, Siddhartha and Bickel, Bernd},
  booktitle = {Advances in Neural Information Processing Systems (NeurIPS)},
  year = {2025},
  volume = {38},
  doi = {10.52202/085713-4845}
}

@article{si2026complex,
  title = {Complex physics-informed neural network},
  author = {Si, Chenhao and Yan, Ming and Li, Xin and Xia, Zhihong},
  journal = {Journal of Computational Physics},
  year = {2026},
  volume = {553},
  pages = {114713},
  doi = {10.1016/j.jcp.2026.114713}
}

@article{jagtap2020extended,
  title = {Extended physics-informed neural networks ({XPINNs}): A generalized space-time domain decomposition based deep learning framework},
  author = {Jagtap, Ameya D and Karniadakis, George Em},
  journal = {Communications in Computational Physics},
  year = {2020},
  volume = {28},
  number = {5},
  pages = {2002--2041}
}

@article{jagtap2020adaptive,
  title = {Adaptive activation functions accelerate convergence in deep and physics-informed neural networks},
  author = {Jagtap, Ameya D and Kawaguchi, Kenji and Karniadakis, George Em},
  journal = {Journal of Computational Physics},
  year = {2020},
  volume = {404},
  pages = {109136}
}

@article{lu2021physics,
  title = {Physics-informed neural networks with hard constraints for inverse design},
  author = {Lu, Lu and Pestourie, Raphael and Yao, Wenjie and others},
  journal = {SIAM Journal on Scientific Computing},
  year = {2021},
  volume = {43},
  number = {6},
  pages = {B1105--B1132}
}

@article{mao2020physics,
  title = {Physics-informed neural networks for high-speed flows},
  author = {Mao, Zhiping and Jagtap, Ameya D and Karniadakis, George Em},
  journal = {Computer Methods in Applied Mechanics and Engineering},
  year = {2020},
  volume = {360},
  pages = {112789}
}

@inproceedings{desai2022one,
  title = {One-Shot Transfer Learning of Physics-Informed Neural Networks},
  author = {Desai, Shaan and Mattheakis, Marios and Joy, Hayden and Protopapas, Pavlos and Roberts, Stephen},
  booktitle = {2nd AI4Science Workshop at the International Conference on Machine Learning (ICML)},
  year = {2022},
  url = {https://openreview.net/forum?id=1AspJ4zzeqq}
}

@inproceedings{tancik2020fourier,
  title = {{Fourier} Features Let Networks Learn High Frequency Functions in Low Dimensional Domains},
  author = {Tancik, Matthew and Srinivasan, Pratul and Mildenhall, Ben and Fridovich-Keil, Sara and others},
  booktitle = {Advances in Neural Information Processing Systems (NeurIPS)},
  year = {2020},
  volume = {33},
  pages = {7537--7547}
}

@article{kissas2020machine,
  title = {Machine learning in cardiovascular flows modeling: Predicting arterial blood pressure from non-invasive 4D flow {MRI} data},
  author = {Kissas, Georgios and Yang, Yibo and Hwu, Eileen and others},
  journal = {Computer Methods in Applied Mechanics and Engineering},
  year = {2020},
  volume = {358},
  pages = {112623}
}

@article{arzani2021uncovering,
  title = {Uncovering near-wall blood flow from sparse data with physics-informed neural networks},
  author = {Arzani, Amirhossein and Wang, Jian-Xun and D'Souza, Roshan M},
  journal = {Physics of Fluids},
  year = {2021},
  volume = {33},
  number = {7}
}

@article{zhang2023physics,
  title = {Physics-informed neural networks ({PINNs}) for 4D hemodynamics prediction: An investigation of optimal framework based on vascular morphology},
  author = {Zhang, Xuelan and Mao, Baoyan and Che, Yue and Kang, Jiaheng and Luo, Mingyao and Qiao, Aike and others},
  journal = {Computers in Biology and Medicine},
  year = {2023},
  volume = {164},
  pages = {107287}
}

@article{yu2025review,
  title = {Review of physics-informed neural networks in hemodynamics},
  author = {Yu, Xianglong and others},
  journal = {Engineering Applications of Artificial Intelligence},
  year = {2025},
  volume = {163},
  pages = {112834}
}

@article{suk2026physics,
  title = {Physics-informed graph neural networks for flow field estimation in carotid arteries},
  author = {Suk, Julian and Alblas, Dieuwertje and Hutten, Barbara A. and Wiegman, Albert and Brune, Christoph and van Ooij, Pim and Wolterink, Jelmer M.},
  journal = {Medical Image Analysis},
  year = {2026},
  volume = {110},
  pages = {103974},
  doi = {10.1016/j.media.2026.103974}
}

@article{lin2022reasonable,
  title={The Reasonable Effectiveness of Random Weighting: A Litmus Test for Multi-Task Learning},
  author={Lin, Baijiong and Ye, Feiyang and Zhang, Yu and Tsang, Ivor},
  journal={Transactions on Machine Learning Research},
  issn={2835-8856},
  year={2022},
  url={https://openreview.net/forum?id=jjtFD8A1Wx}
}

@inproceedings{chen2020just,
  title={Just Pick a Sign: Optimizing Deep Multitask Models with Gradient Sign Dropout},
  author={Chen, Zhao and Ngiam, Jiquan and Yan, Xinyang and Dumoulin, Vincent and Anguelov, Dragomir and Shlens, Jonathon},
  booktitle={Advances in Neural Information Processing Systems (NeurIPS)},
  volume={33},
  pages={2039--2050},
  year={2020}
}

@inproceedings{liu2023famo,
  title={{FAMO}: Fast Adaptive Multitask Optimization},
  author={Liu, Bo and Feng, Yihao and Stone, Peter and Liu, Qiang},
  booktitle={Advances in Neural Information Processing Systems (NeurIPS)},
  volume={36},
  year={2023}
}

@article{wang2019dynamic,
  title={Dynamic Graph {CNN} for Learning on Point Clouds},
  author={Wang, Yue and Sun, Yongbin and Liu, Ziwei and Sarma, Sanjay E. and Bronstein, Michael M. and Solomon, Justin M.},
  journal={ACM Transactions on Graphics},
  volume={38},
  number={5},
  pages={1--12},
  year={2019}
}

@inproceedings{qi2017pointnetplusplus,
  title={{PointNet++}: Deep Hierarchical Feature Learning on Point Sets in a Metric Space},
  author={Qi, Charles R. and Yi, Li and Su, Hao and Guibas, Leonidas J.},
  booktitle={Advances in Neural Information Processing Systems (NeurIPS)},
  volume={30},
  year={2017}
}

@inproceedings{takamoto2022pdebench,
  title = {{PDEBench}: An Extensive Benchmark for Scientific
           Machine Learning},
  author = {Takamoto, Makoto and Praditia, Timothy and
            Leiteritz, Raphael and MacKinlay, Daniel and
            Alesiani, Francesco and Pfl{\"u}ger, Dirk and
            Niepert, Mathias},
  booktitle = {Advances in Neural Information Processing Systems
               (NeurIPS)},
  volume = {35},
  year = {2022},
  doi = {10.52202/068431-0117}
}

@article{li2026flowpredictor,
  title = {{FlowPredictor--Corrector}: A Hemodynamics-Guided Two-Step Deep Learning Framework for Vascular Flow Prediction},
  author = {Li, Zhuo and Zeng, Yao and Wang, Mengfei and Yang, Yulu and Pan, Meixiu and Liu, Ao and Sun, Qiang and Zhao, Haifeng and Zhang, Ruipeng and Li, Yuehua},
  journal = {IEEE Journal of Biomedical and Health Informatics},
  year = {2026},
  publisher = {IEEE},
  doi = {10.1109/JBHI.2026.3741575}
}

\end{document}